\documentclass[letterpaper]{article} 
\usepackage{aaai2027}  
\nocopyright 
\usepackage[hyphens]{url}  
\usepackage{graphicx} 
\usepackage{natbib}  
\usepackage{caption} 
\usepackage{amsmath}
\usepackage{amssymb}
\usepackage{booktabs}
\usepackage{multirow}
\usepackage{makecell}

\title{Make Diffusion Models Quasi-Autoregressive for 3D Reconstruction} 
\author{Junjia Han, Liang Han
}
\affiliations{
Harbin Institute of Technology \\
hanlone@connect.hku.hk, han.liang@hit.edu.cn
}
\begin{document}
\maketitle
\begin{abstract}
Multi-view diffusion models generate images from a single reference view for 3D reconstruction, yet their one-shot parallel generation paradigm forces extrapolation up to 180$^\circ$, causing geometric consistency to degrade sharply at large angular distances. Autoregressive methods alleviate this by conditioning on nearby views but introduce unbounded error accumulation. We propose MADAR (MAke Diffusion models quasi-Autoregressive for 3D Reconstruction), a lightweight and general fine-tuning scheme that adapts conventional multi-view diffusion models into a two-stage quasi-autoregressive generation paradigm. Through five transferable components---a four-mode mixed training curriculum, general LoRA architecture adaptation, pixel-level reference pathway expansion, dual camera pose injection (absolute and relative), and a cross-stage feature bridge---MADAR halves the maximum angular extrapolation distance, enabling each generation step to rely on nearby reference frames while suppressing cross-stage error accumulation through feature-space structural priors. Experiments on V3D, Zero123++, and SyncDreamer demonstrate consistent improvements in both 2D multi-view quality and downstream 3D reconstruction, with MEt3R metric analysis confirming substantially enhanced cross-view consistency, particularly at distant angular ranges.
\end{abstract}
\section{Introduction}
\begin{figure}[t]
\centering
\includegraphics[width=0.9\columnwidth]{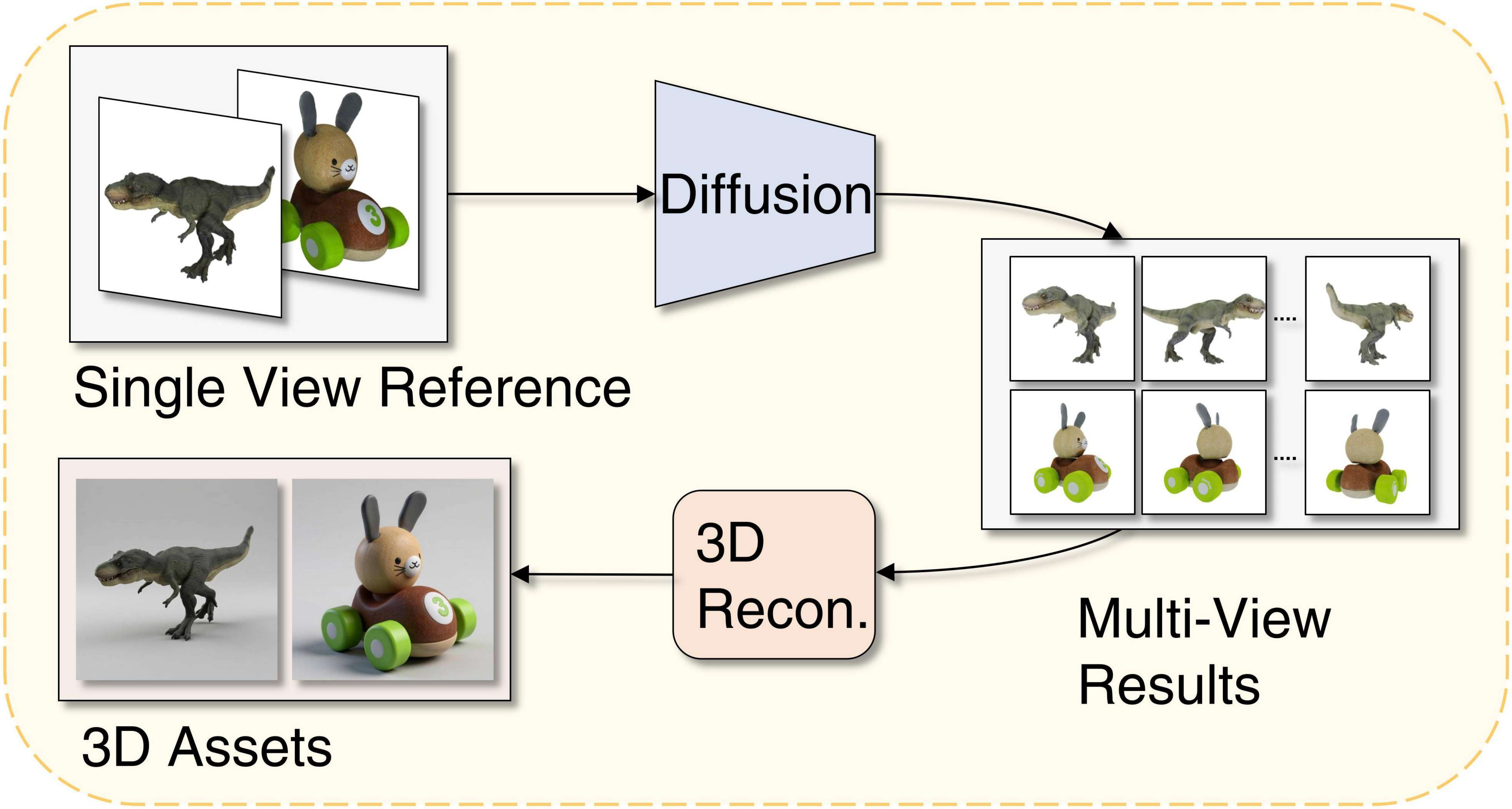}
\caption{A typical pipeline of single-view 3D reconstruction. ``Diffusion'' denotes a pretrained multi-view diffusion model that generates full $360^\circ$ multi-view images from a single reference. ``3D Recon.'' denotes downstream 3D reconstruction algorithms such as NeRF, NeuS, or 3DGS.}
\label{fig1}
\end{figure}

Reconstructing 3D assets from a single view remains a central challenge in 3D vision, with broad applications in film, gaming, digital twins, and e-commerce~\cite{shan20243d, chen2025comprehensive}. As illustrated in Fig.~\ref{fig1}, a typical pipeline first generates full $360^\circ$ multi-view images from a single reference using a pretrained diffusion model, then reconstructs 3D geometry via algorithms such as NeRF~\cite{mildenhall2021nerf}, NeuS~\cite{wang2021neus}, or 3DGS~\cite{kerbl20233d, zhang2025advances, gorjian2025exploring}. However, previous multi-view diffusion models generally suffer from consistency degradation as the angular distance between views increases~\cite{luo20253denhancer, galanakis2025spinmeround}. Since the quality of these generated multi-view images directly determines the fidelity of the final 3D reconstruction, improving multi-view consistency is a key challenge for the entire pipeline. As the very first and most fundamental step, multi-view diffusion models need new techniques to unlock the full potential of single-view 3D asset generation~\cite{liu2025survey, wang2025diffusion}.

Meanwhile, feed-forward 3D models have achieved high efficiency yet face a fundamental limit: pure reconstruction methods~\cite{wang2024dust3r, wang2025vggt} only predict 3D geometry from visible regions but cannot hallucinate unseen content. Some generation models~\cite{tang2024lgm, xu2024instantmesh} can hallucinate but produce stochastic and uncontrollable unseen regions. By contrast, diffusion-based generation leverages priors from large-scale 2D pretraining for structured, semantically plausible hallucination—a core advantage over feed-forward alternatives~\cite{huang2026gen3r, zhou2026freefix}. Furthermore, even state-of-the-art feed-forward reconstructors produce artifacts when fed inconsistent multi-view inputs, making diffusion models, the upstream view-synthesis stage, a critical bottleneck: their consistency and angular coverage determine the entire 3D generation pipeline~\cite{yang2024magic, han2024flex3d}.

Recently, autoregressive multi-view models have emerged as a promising direction~\cite{hu2025auto, kong2025causnvs}. The autoregressive paradigm abandons the traditional one-shot “one-to-all” parallel multi-view generation approach; its core motivation is to address the poor long-range consistency and the non-scalable number of views that plague conventional multi-view generation. However, the inherent error accumulation problem of autoregressive methods still severely compromises the performance of this line of work in generating more distant or denser views~\cite{le2026umami}. Moreover, the discussion and solutions regarding the potential loop-closure consistency problem in autoregressive generation remain limited~\cite{de2026artifixer}.

To address these issues, we propose a lightweight and general fine-tuning scheme for multi-view diffusion models, \textbf{MA}ke \textbf{D}iffusion models quasi-\textbf{A}utoregressive for 3D \textbf{R}econstruction (MADAR). Our contributions are as follows:
\begin{itemize}
\item We propose the quasi-autoregressive (QAR) paradigm, which decomposes one-shot parallel generation into a two-stage conditional prediction, halving the maximum extrapolation distance and structurally resolving error accumulation and loop-closure inconsistency.
\item We develop five transferable components that instantiate QAR across diverse backbones.
\item Experiments on Zero123++, SyncDreamer, and V3D demonstrate that MADAR markedly enhances the geometric consistency and texture fidelity of object-centric full-coverage multi-view images, and directly improves the quality of downstream 3D reconstruction tasks.
\end{itemize}
\section{Related Work}
\subsubsection{Multi-view Diffusion Models.} Prior work has demonstrated the strong multi-view generation capabilities of diffusion models~\cite{xu2024grm}. The diffusion prior learned from large-scale pretraining enables them to synthesize full-coverage multi-view images from a single reference view for 3D reconstruction. Some works augment the diffusion model with additional attention or spatial/geometric prior modules to enhance cross-view consistency~\cite{liu2024syncdreamer, shi2024mvdream}, while others adapt pretrained video diffusion models~\cite{voleti2024sv3d, chen2024v3d}, leveraging their temporal prior for $360^\circ$ turntable generation. However, recent analysis~\cite{asim2025met3r} has shown that multi-view consistency in diffusion models generally decays as the angular distance between views increases, and that video diffusion models tend to exhibit better multi-view consistency than multi-view diffusion models.
\subsubsection{Anchor-Frame-based Diffusion Models.} Beyond generating all views in one shot, existing studies have decomposed the multi-view pipeline into a multi-stage scheme of ``first generating anchor frames, then infilling target frames''~\cite{gao2024cat3d, zhou2025stable}. The core motivation is to alleviate the long-range consistency problem and the fixed number of generated views in traditional approaches. Yet such schemes inevitably introduce periodic local consistency jumps at the boundaries where anchor frames meet~\cite{xie2025sv4d, liu2026had}. Under the block-wise generation paradigm, 3D consistency constraints are only enforced within each infilling window, while the junction regions between segments lack alignment---a problem that shares the same root as the global loop-closure consistency issue. These local consistency jumps significantly degrade the geometric quality of downstream 3D reconstruction, introducing texture ghosts and geometric discontinuities.
\subsubsection{Autoregressive Methods.} Autoregressive methods model multi-view generation as a sequential prediction process, generating each view conditioned on previously generated views. By leveraging the texture overlap between adjacent views as reference, they effectively alleviate the insufficient reference information faced by synchronous diffusion models when generating distant views. Some works achieve per-frame generation through token-level autoregressive prediction with interleaved window conditioning~\cite{yuan2025next, hu2025auto}, while others introduce causal masks and relative pose encodings on top of diffusion backbones~\cite{kong2025causnvs, le2026umami}. However, the inherent error accumulation in autoregressive methods leads to gradual quality degradation in long sequences, and the loop-closure consistency between the first and last views has not been explicitly constrained, remaining an open problem.
\begin{figure}[t]
\centering
\includegraphics[width=0.9\columnwidth]{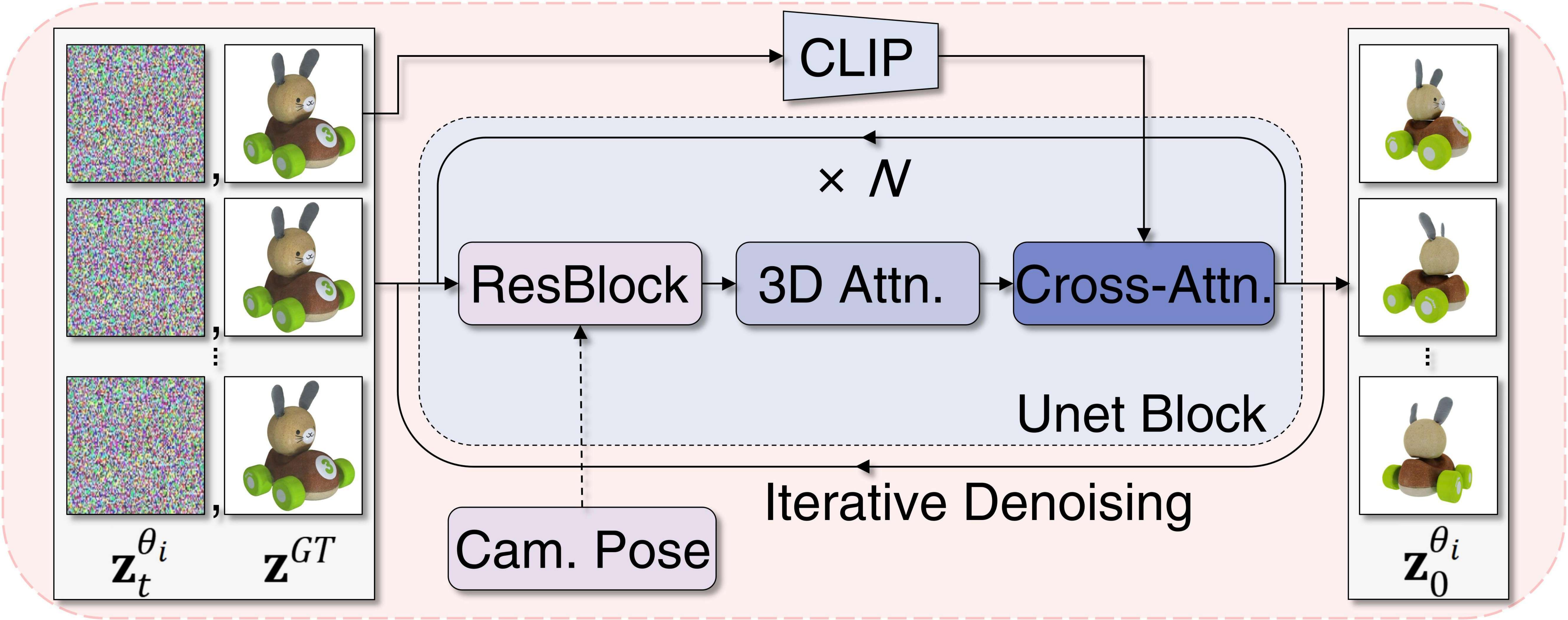}
\caption{The pipeline of a conventional multi-view diffusion model. $\mathbf{z}_{t}^{\theta_i}$ denotes the noisy latent of frame $i$ at denoising step $t$, $\mathbf{z}_{0}^{\theta_i}$ denotes the clean latent of frame $i$ after denoising, and $\mathbf{z}^{\text{GT}}$ denotes the VAE latent of the ground-truth reference image (used for concatenation). ``Cam.\ Pose'' represents per-frame camera poses, ``3D Attn.'' denotes 3D self-attention, and ``Cross-Attn.'' denotes cross-attention.}
\label{fig2}
\end{figure}
\section{Method}
We first introduce the general practices of conventional multi-view diffusion models and video diffusion models. Then, following the logical order from global to local—overall paradigm, training curriculum, architecture implementation, camera representation, and cross-stage consistency mechanism—we present our five technical components in turn.
\subsection{Preliminaries}
In multi-view 3D reconstruction, diffusion models address the most fundamental problem: generating full-coverage multi-view images from a single view. Pretrained diffusion models, having learned geometric, perspective, and material priors from large-scale 2D data, possess the potential for multi-view generation. The prevailing practice is to fine-tune existing diffusion models on 3D rendered data with architectural modifications. As illustrated in Fig.~\ref{fig2}, the typical pipeline of multi-view diffusion models is structured upon several key conditioning mechanisms: pixel-level reference is first injected at the model input; the UNet blocks then integrate cross-view information exchange, camera pose injection, and high-level semantic guidance throughout the iterative denoising process. We detail them below.
\subsubsection{Pixel-level reference injection.} To provide the reference image's visual content to the denoising network, the most common approach is input channel concatenation: appending the reference latent $\mathbf{z}^{\text{GT}}$ to the noisy input along the channel dimension, which enters through the first convolutional layer and imposes an implicit pixel-wise alignment. However, a single reference frame provides limited coverage for views at large angular distances.
\subsubsection{Cross-view information exchange.} Multi-view diffusion models inflate 2D self-attention to 3D for synchronous cross-view sharing, while video diffusion models retain the spatial-temporal architecture and repurpose temporal attention for sequential cross-view information passing. The former achieves global consistency via simultaneous attention across all views; the latter converts temporal priors into spatial consistency through frame-sequential attention. However, attention weights between distant views naturally decay, weakening cross-view alignment at large angular gaps. 
\subsubsection{Camera pose conditioning.} Most methods for 3D reconstruction inject camera poses at the frame level, typically via a small MLP that maps pose parameters to embeddings added to the timestep embedding. Some models omit explicit camera conditioning, relying on fixed view layouts during training. However, frame-level embeddings lack fine-grained spatial awareness for precise geometric reasoning.
\subsubsection{Semantic cross-attention.} High-level semantic signals---typically CLIP embeddings~\cite{radford2021learning} of the reference image---are injected through cross-attention layers as keys and values. This provides the model with global semantic context about the object's identity and appearance. However, global semantics alone lack the local geometric constraints needed for precise cross-view alignment.

In the following, we adopt the naming convention of video diffusion models and use “frame” to denote the image at a particular viewing angle. The full set of viewing angles is taken as $(-180^\circ, 0^\circ] \cup (0^\circ, 180^\circ]$, and the direction from left to right along any given arc is counterclockwise.
\begin{figure}[t]
\centering
\includegraphics[width=0.9\columnwidth]{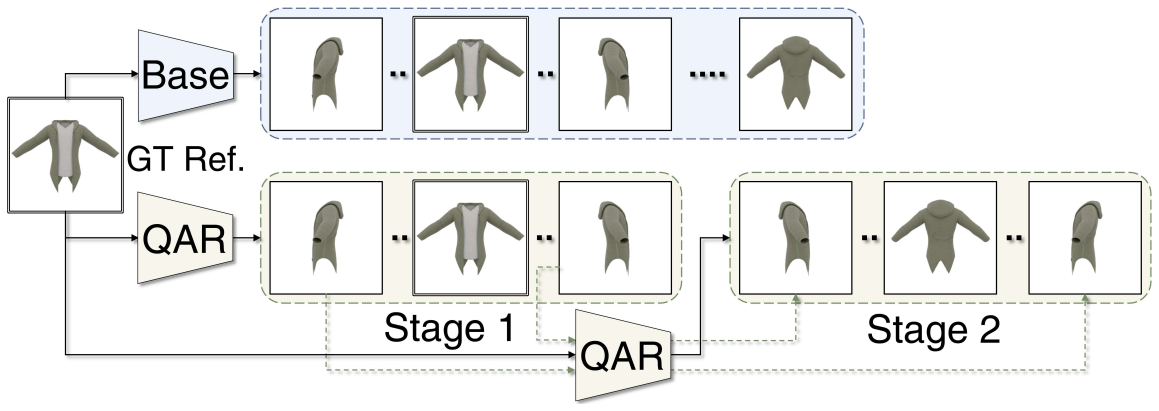}
\caption{Our two-stage quasi-autoregressive diffusion model vs.\ the conventional ``one-to-all'' paradigm (denoted as ``Base''). ``GT Ref.'' denotes the single GT reference frame.}
\label{fig3}
\end{figure}
\subsection{Two-stage Quasi-Autoregressive (QAR)}
Taking full $360^\circ$ horizontal surrounding views as an example, let the set of all view frames be $\mathcal{V} = \{x_\theta\}_{\theta \in \Theta}$. The traditional parallel generation $p(\mathcal{V} \mid x_{\text{ref}}) = p(x_{\theta_1}, \dots, x_{\theta_N} \mid x_{\text{ref}})$ forces the model to extrapolate up to $180^\circ$ from the single ground-truth (GT) reference frame $x_{\text{ref}}$ (set to $0^\circ$). However, $x_{\text{ref}}$ and $x_{\theta_N}$ inherently differ in both structure and texture, making such an inference mapping naturally difficult. This generation strategy directly leads to the multi-view inconsistency commonly observed in previous conventional multi-view diffusion models, with consistency monotonically decreasing as the angular distance grows.

A natural solution is to shorten the required extrapolation distance. As illustrated in Fig.~\ref{fig3}, unlike the conventional ``one-to-all'' paradigm, we decompose the joint distribution of one-shot parallel prediction into a two-stage conditional prediction, halving the maximum angular extrapolation distance so that the prediction relies on nearby reference frames. Concretely, we partition $\Theta$ into two semi-arcs $\Theta^{(1)}$ and $\Theta^{(2)}$ with an overlapping region $\Theta^{\cap} = \Theta^{(1)} \cap \Theta^{(2)}$, and adopt a sequential two-stage conditional prediction:
\begin{multline}
p(\mathcal{V} \mid x_{\text{ref}}) =
p\bigl(\{x_\theta\}_{\theta \in \Theta^{(1)}} \mid x_{\text{ref}}\bigr) \\
\cdot p\bigl(\{x_\theta\}_{\theta \in \Theta^{(2)}} \mid x_{\text{ref}}, \{x_\theta\}_{\theta \in \Theta^{\cap}}\bigr).
\end{multline}

Stage~1 extrapolates from the arc center $x_{\text{ref}}$ toward both arc ends to generate $\Theta^{(1)}$; Stage~2 interpolates from the arc ends $\Theta^{\cap}$ toward the arc center to generate $\Theta^{(2)}$. Its key advantage is that the maximum angular distance from any target frame to its nearest reference, to its left or right, never exceeds $90^\circ$ (i.e., $\Delta_{\max} \leq \pi/2$, halved from $\pi$ in parallel generation), keeping each prediction step within a well-conditioned range.

Compared with fully autoregressive generation $p(x_{\theta_{i+1}} \mid x_{\theta_1}, \dots, x_{\theta_i})$, which suffers from unbounded error accumulation and inherent loop-closure inconsistency, our two-stage approach restricts error to a single step, thereby structurally minimizing error accumulation by design. Moreover, Stage~2 reconstructs the overlapping frames, thereby enforcing multi-view consistency between the non-overlapping frames within Stage~2 and the overlapping frames, and consequently guarantees multi-view consistency between Stage~2 and Stage~1, which eliminates local consistency jumps.
\subsection{Three-Reference-Frame Conditioning and Four-Mode Mixed Training Curriculum}
To realize the two-stage QAR paradigm, we design a four-mode mixed training curriculum. As discussed, Stage~1 performs center-outward extrapolation and Stage~2 performs end-inward interpolation. We decouple the two generation patterns and the two stages: Mode A (center-outward extrapolation) and Mode B (end-inward interpolation), across Stage~1 $[-90^\circ, 90^\circ]$ and Stage~2 $[90^\circ, 180^\circ] \cup (-180^\circ, -90^\circ]$. For each stage $s$, Mode A uses the arc center $\theta^{\star}_s$ as reference, while Mode B uses the two arc endpoints $\theta^{\text{lo}}_s, \theta^{\text{hi}}_s$ (where $\star$ = $0^\circ$ or $180^\circ$, and lo/hi denote the leftmost/rightmost angles).

Across all four mode-stage combinations, a target frame always requires: (i)~the global $0^\circ$ GT reference, (ii)~a nearby reference to its left, and (iii)~a nearby reference to its right---though one of the latter two may be absent. This motivates a unified three-slot reference-frame triplet that subsumes all four modes. When generating a particular frame $x_{\theta_i}$, we define a selection function that outputs this triplet:
\begin{equation}
\mathcal{S}_m(i) = \bigl(\mathbf{r}_1(i),\; \mathbf{r}_2^m(i),\; \mathbf{r}_3^m(i)\bigr),
\end{equation}
where $m \in \{\text{A}, \text{B}\}$ is the mode indicator, $i \in \mathcal{I}^{(s)}$ is the frame index in stage $s$, and $\mathbf{r}_1(i)$ is the global $0^\circ$ GT reference. The superscripts on $\mathbf{r}_2^m, \mathbf{r}_3^m$ denote the mode-dependent left and right reference slots. For frame $i$ (angle $\theta_i$), define the offset $\delta_i = \theta_i$ for Stage~1 and $\delta_i = -\theta_i$ for Stage~2. The global GT reference always occupies the first slot: $\mathbf{r}_1(i) = x_{\text{ref}}$. The two conditional slots are then filled as follows:
\begin{align}
\mathbf{r}_2^{\text{A}}(i) &= [\delta_i \geq 0] \cdot x_{\theta^{\star}_s}, &
\mathbf{r}_3^{\text{A}}(i) &= [\delta_i \leq 0] \cdot x_{\theta^{\star}_s}, \\[2pt]
\mathbf{r}_2^{\text{B}}(i) &= [\delta_i \leq 0] \cdot x_{\theta^{\text{lo}}_s}, &
\mathbf{r}_3^{\text{B}}(i) &= [\delta_i \geq 0] \cdot x_{\theta^{\text{hi}}_s},
\end{align}
where $[\cdot]$ denotes the Iverson bracket ($1$ if true, $0$ otherwise). The above reference-frame selection rules guarantee the following: (i) a nearby reference frame within $90^\circ$ is always available for every target frame; (ii) Stage~1 and Stage~2 are fully symmetric: for any target view, the model has learned to reason from a nearby reference to either its left or right, so the full multi-view generation can be performed using either (Mode A in Stage~1, Mode B in Stage~2) or (Mode A in Stage~2, Mode B in Stage~1); (iii) the four modes can be trained jointly because they reduce to the same underlying operation: predicting a target frame from $x_{\text{ref}}$ and a nearby reference within $90^\circ$, thereby preventing any single mode from failing; and (iv) the farthest back view is unbiased, as both endpoint frames serve as references, thus avoiding loop-closure inconsistency by design. Correspondingly, the semantic (e.g., CLIP) embeddings are arranged into a triplet $\mathbf{s}_1, \mathbf{s}_2, \mathbf{s}_3$ synchronized with the reference frames; when $\mathbf{r}_j = \mathbf{0}$, we set $\mathbf{s}_j = \mathbf{0}$. The four-mode training loss is:
\begin{multline}
\mathcal{L} = \mathbb{E}_{s \sim \text{Uniform}\{1,2\}} \mathbb{E}_{m \sim \text{Uniform}\{\text{A},\text{B}\}} \\
\mathbb{E}_{i \sim \mathcal{U}(\mathcal{I}^{(s)})} \bigl[ \ell\bigl(\hat{x}_{\theta_i}, x_{\text{ref}}; \mathcal{S}_m(i)\bigr) \bigr],
\end{multline}
where $\mathcal{U}(\mathcal{I}^{(s)})$ denotes the uniform distribution over the frame indices of stage $s$, $\ell(\cdot)$ is the denoising loss function (v-prediction/$\epsilon$-prediction loss), and $\hat{x}_{\theta_i}$ is the model's predicted output for view $\theta_i$. In effect, through this fine-tuning, the model shifts from generating all views from a single reference frame to predicting target frames with each frame conditioned on a distinct triplet of reference frames.
\subsection{General Model Architecture Adaptation}
To accommodate the four-mode mixed training curriculum described in the previous section, we devise a set of model-agnostic general adaptation strategies for the overall architecture of multi-view diffusion models. These are primarily implemented through Low-Rank Adaptation (LoRA)~\cite{hu2022lora} and expansion of the first convolutional layer.
\subsubsection{General LoRA Injection Strategy.} We apply Low-Rank Adaptation (LoRA) to four functional types of UNet layers:
\begin{itemize}
    \item \textbf{Spatial feature transformation layers}: the convolutional/linear layers in ResBlocks that control how spatial information is transmitted across resolutions.
    \item \textbf{Condition modulation projection layers}: the linear layers in ResBlocks that project global conditioning signals (e.g., timesteps) into the feature space, enabling the model to incorporate newly introduced camera pose conditions.
    \item \textbf{Attention Q/K/V/O projections}: the query, key, value, and output projections in self- and cross-attention. Fine-tuning these layers enables correct cross-view information processing under the new multi-reference conditioning paradigm, regardless of the underlying attention mechanism (temporal, 3D, or reference attention).
    \item \textbf{Attention input/output projections}: the linear projections before and after each attention module that control how features enter and leave the attention blocks.
\end{itemize}
By identifying the target layers through the above functional roles, the same adaptation can be transferred to diffusion models with a compatible UNet architecture. All original weights remain frozen, except for the model-specific expansion detailed below (e.g., the first-layer convolution for channel-concatenation-based models).
\subsubsection{Pixel-Level Reference Pathway Expansion.} To accommodate the three-reference-frame conditioning paradigm, we extend models' pixel-level reference injection pathway---the mechanism feeding the reference image's encoded representation into the denoising network---from one to three reference frames. Existing paradigms fall into two main types, differing in their inductive bias on spatial correspondence:
\begin{itemize}
    \item \textbf{Input channel concatenation.} For features with shape $[B, T, C, H, W]$, each frame independently concatenates its own reference latents ($C \to C{+}\Delta c$), ensuring strict per-frame reference isolation. We expand the first-layer channels from $c_{\text{in}}$ to $c_{\text{in}} + \Delta c$ with zero-initialized weights, preserving the pretrained prior: $\widetilde{\mathbf{W}}_0 \ast [\mathbf{z}; \mathbf{x}_{\text{ref}}] = \mathbf{W}_0 \ast \mathbf{z}$. The expanded first-layer convolution is fully trained simultaneously with the LoRA modules.
    \item \textbf{Reference attention (K/V sharing).} The reference image independently passes through the UNet, and its self-attention K/V matrices are appended to the target's self-attention, avoiding forced spatial correspondence. To extend, we pass three references through the same pathway and concatenate their K/V matrices with the original. The expansion modifies only the reference input pipeline, with new K/V entries zero-initialized for stable onset.
\end{itemize}
\subsection{Camera Pose Injection}
Multi-view diffusion models implicitly encode pose relationships from their training curriculum, yet this implicit signal is insufficient for precise angular discrimination---especially under our multi-reference, four-mode curriculum with target views unseen during the base model's original training. We therefore inject explicit pose signals through two complementary pathways that strengthen this implicit awareness: \textbf{absolute pose} specifies at which angle the current frame resides, while \textbf{relative pose} specifies the geometric offset between a reference frame and the current frame. Both pathways adopt Plücker ray coordinates~\cite{zhang2024cameras}, with injection points adapted to each model's architecture.
\subsubsection{Absolute Pose.} For each frame with camera $c$, we compute its per-pixel Plücker coordinate map $\boldsymbol{\rho}_c = [\mathbf{d}_c; \mathbf{o}_c \times \mathbf{d}_c] \in \mathbb{R}^{H \times W \times 6}$ and inject it via Adaptive Instance Normalization (AdaIN) modulation~\cite{huang2017arbitrary}: a CNN + MLP maps $\boldsymbol{\rho}_c$ to scale/shift parameters $(\boldsymbol{\gamma}_c, \boldsymbol{\beta}_c)$ that modulate ResBlock normalization: $\text{AdaIN}(\mathbf{h}) = \boldsymbol{\gamma}_c \odot \text{Norm}(\mathbf{h}) + \boldsymbol{\beta}_c$. This provides spatially-conditioned priors that frame-level scalar embeddings cannot capture. It is complementary to existing camera conditioning: primarily for models without explicit pose input, and a fine-grained supplement for models embedded camera parameters at the frame level.
\subsubsection{Relative Pose.} For reference frame $j$, we spatially average its Plücker map to obtain $\bar{\boldsymbol{\rho}}_j$, project it through a zero-initialized two-layer MLP, and add the result to the corresponding semantic conditioning token $\mathbf{s}_j$ (e.g., the CLIP embedding): $\tilde{\mathbf{s}}_j = \mathbf{s}_j + f_{\text{proj}}(\bar{\boldsymbol{\rho}}_j)$. This explicitly encodes relative pose, increasing the mutual information $I(\tilde{\mathbf{s}}_j; \theta_{\text{ref}} - \theta_{\text{target}})$ and reducing reliance on implicit geometry inference.
\begin{figure}[t]
\centering
\includegraphics[width=0.9\columnwidth]{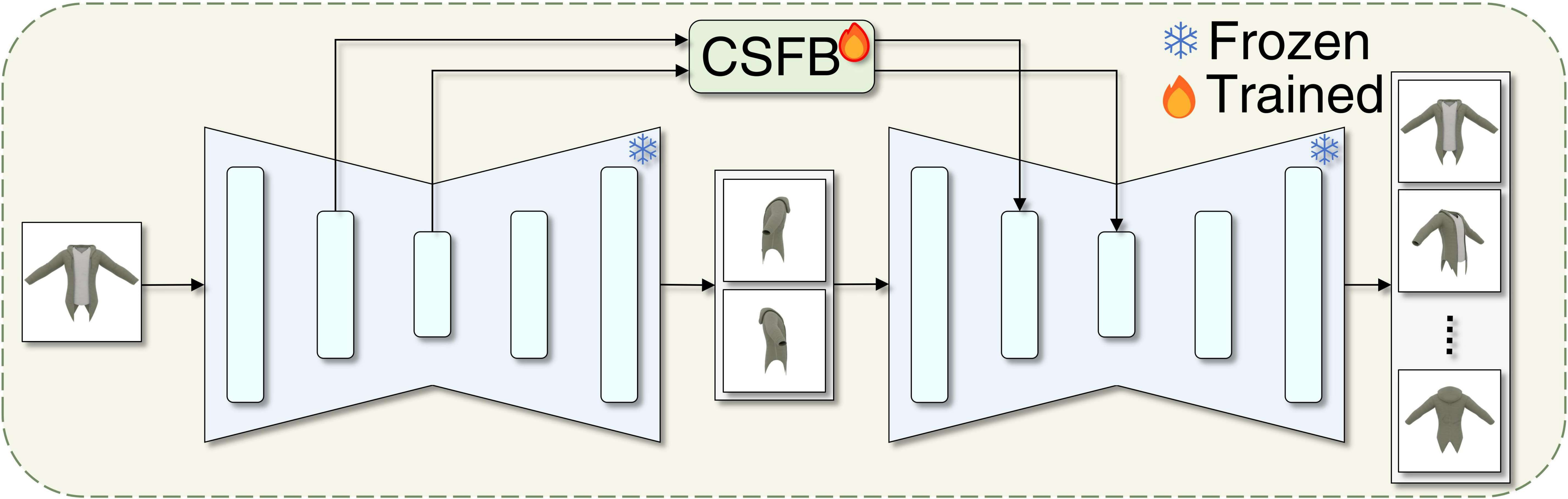}
\caption{The Cross-Stage Feature Bridge (CSFB) transfers global structural priors across stages.}
\label{fig4}
\end{figure}
\begin{table*}[t]
\small
\centering
\begin{tabular}{llccccc|ccc}
  \toprule
  Base Model & Method & FID$\downarrow$ & CLIP$\uparrow$ (\%) & PSNR$\uparrow$ & LPIPS$\downarrow$ & SSIM$\uparrow$ & \makecell{MEt3R\\Overall$\downarrow$} & \makecell{MEt3R\\Near$\downarrow$} & \makecell{MEt3R\\Far$\downarrow$} \\
  \midrule
  MV-AR~\cite{hu2025auto} & Original & 31.28 & 80.64 & 21.15 & 0.2135 & 0.7684 & 0.2614 & 0.0863 & 0.4866 \\
  \midrule
  \multirow{3}{*}{\makecell{Zero123++\\~\cite{shi2023zero123++}}} & Original & 42.78 & 77.95 & 17.18 & 0.3309 & 0.6494 & 0.1838 & 0.1217 & 0.2678 \\
   & MADAR-GT & 24.82 & 80.59 & 20.26 & 0.1744 & 0.7540 & 0.1131 & 0.1198 & 0.1075 \\
   & MADAR-QAR & 29.27 & 79.43 & 19.07 & 0.1969 & 0.7302 & 0.1261 & 0.1198 & 0.1281 \\
  \midrule
  \multirow{3}{*}{\makecell{SyncDreamer\\~\cite{liu2024syncdreamer}}} & Original & 35.53 & 78.37 & 18.69 & 0.3122 & 0.6581 & 0.0782 & 0.0460 & 0.1207 \\
   & MADAR-GT & 13.19 & 82.34 & \underline{21.23} & \underline{0.1679} & \underline{0.7959} & 0.0518 & 0.0434 & 0.0628 \\
   & MADAR-QAR & 17.31 & 82.18 & 20.31 & 0.1836 & 0.7692 & 0.0557 & 0.0434 & 0.0717 \\
  \midrule
  \multirow{3}{*}{\makecell{V3D\\~\cite{chen2024v3d}}} & Original & 21.63 & 79.34 & 20.61 & 0.2614 & 0.7252 & 0.0394 & \underline{0.0211} & 0.0596 \\
   & MADAR-GT & \textbf{9.56} & \textbf{83.03} & \textbf{21.94} & \textbf{0.1431} & \textbf{0.8167} & \textbf{0.0198} & \textbf{0.0205} & \textbf{0.0194} \\
   & MADAR-QAR & \underline{12.97} & \underline{82.48} & 21.12 & 0.1711 & 0.7938 & \underline{0.0219} & \textbf{0.0205} & \underline{0.0252} \\
  \bottomrule
\end{tabular}
\caption{2D generation quality and cross-view consistency on Objaverse-XL. Left: per-view image quality and semantic fidelity. Right: MEt3R is computed on consecutive frame pairs (i, i+1) in a sliding window, then averaged. Near: pairs within the Stage~1 coverage ($\leq90^\circ$ from the $0^\circ$ reference); Far: pairs beyond $90^\circ$. MV-AR: an autoregressive baseline. MADAR-GT: both stages conditioned on GT references. MADAR-QAR: Stage~2 conditioned on Stage~1 outputs.}
\label{tab:2d_compare}
\end{table*}
\begin{table}[t]
\small
\centering
\begin{tabular}{lcccc}
  \toprule
  Method & \makecell{Junc.\\LPIPS$\downarrow$} & \makecell{Non-J.\\LPIPS$\downarrow$} & \makecell{Junc.\\MEt3R$\downarrow$} & \makecell{Non-J.\\MEt3R$\downarrow$}\\
  \midrule
  V3D baseline & 0.2613 & 0.2616 & 0.0386 & 0.0394 \\
  MADAR-GT & \underline{0.2041} & \textbf{0.1317} & \underline{0.0325} & \textbf{0.0198} \\
  MADAR-QAR & \textbf{0.1728} & \underline{0.1697} & \textbf{0.0224} & \underline{0.0219} \\
  \bottomrule
\end{tabular}
\caption{LPIPS and MEt3R at stage-junction ($\pm90^\circ$ overlap) vs.\ non-junction views. MADAR-GT conditions Stage~2 on GT references instead of overlapping frames, causing local consistency jumps at junctions; MADAR-QAR reconstructs overlapping frames, eliminating the jumps.}
\label{tab:junction}
\end{table}
\subsection{Cross-Stage Feature Bridge}
\subsubsection{Motivation.} As outlined above, after generating the views $\{x_\theta\}_{\theta \in \Theta^{(1)}}$ in Stage~1, Stage~2 proceeds to generate the remaining views $\{x_\theta\}_{\theta \in \Theta^{(2)} \setminus \Theta^{\cap}}$ conditioned on the overlapping frames $\{x_\theta\}_{\theta \in \Theta^{\cap}}$. This stage-wise transfer inevitably accumulates errors in pixel space, similar to autoregressive drift in sequential generation. Unlike autoregressive methods that only pass pixel-level outputs to subsequent steps, we observe that Stage~1's deep UNet features encode richer 3D structural priors than its final pixel outputs. Meanwhile, the three reference frames provide \emph{local} pixel-level guidance for nearby views, but lack \emph{global} structural awareness for distant views. We therefore introduce the \textbf{Cross-Stage Feature Bridge (CSFB)}, as illustrated in Fig.~\ref{fig4}, which complements local pixel references with global feature-level structural priors from Stage~1 with three modulation mechanisms:
\begin{equation}
\tilde{\mathbf{h}}^{(2)}_{l,t} = \mathbf{h}^{(2)}_{l,t} + g(t) \cdot \bigl(1 + w(\theta)\bigr) \cdot \mathcal{A}_l\bigl(\mathbf{h}^{(1)}_{l}\bigr),
\end{equation}
where $\mathbf{h}^{(s)}_{l,t}$ is the UNet feature at stage $s$, layer $l$, denoising step $t$. Concretely, the \textbf{feature adapter} $\mathcal{A}_l(\mathbf{h}) = \mathbf{W}_l^{(2)} \cdot \text{SiLU}\bigl( \mathbf{W}_l^{(1)} \cdot \text{GN}\bigl( \text{FrameMix}(\mathbf{h}) \bigr) \bigr)$ normalizes Stage~1's deep features (from the end of the downsampling path and the bottleneck layer) via GroupNorm, mixes information across frames through a learned linear projection ($\text{FrameMix}$), and projects the result into Stage~2's feature space; $\mathbf{W}_l^{(2)}$ is zero-initialized so that training begins with no injection. The \textbf{timestep gating} $g(t) = \sigma(\mathbf{w}_g^\top \text{SiLU}(\mathbf{h}_t^{\text{time}})) \in (0,1)$, with timestep embedding $\mathbf{h}_t^{\text{time}}$ and learnable weight $\mathbf{w}_g$, exploits the decreasing SNR characteristic of diffusion denoising~\cite{karras2022elucidating}; injection is strengthened in early steps where global 3D structure is determined, and reduced in later steps to preserve texture freedom from appearance copying. The \textbf{angular distance modulation} $w(\theta) = \sigma(\alpha_v) \cdot \frac{\min_{\theta' \in \Theta^{(1)}} |\theta - \theta'|}{\Delta_{\max}}$ (with learnable scalar $\alpha_v$ zero-initialized) suppresses additional injection for overlapping frames (where the nearest Stage-1 distance is 0, minimizing modification to already-accurate regions) and strengthens it for distant frames, transferring structural priors from Stage~1 to alleviate long-range consistency degradation.
\section{Experiments}
\subsection{Experimental Setup}
\subsubsection{General Adaptation Protocol.} MADAR modifies multi-view diffusion models through the five components, always freezing the UNet backbone and training only the newly introduced parameters. Training proceeds in two phases: Phase~1 jointly trains LoRA adapters, the pixel-level reference pathway expansion, the absolute pose AdaIN, and the relative pose projection via the four-mode denoising loss $\mathcal{L}$; Phase~2 freezes all Phase~1 parameters and trains only the CSFB modules. At inference, Stage~1 uses Mode~A (center-outward extrapolation from $0^\circ$ GT) to generate views covering $[-90^\circ, 90^\circ]$; Stage~2 uses Mode~B (end-inward interpolation from $\pm90^\circ$ frames) to generate the remaining views, with CSFB injecting Stage~1 deep structural features to suppress error accumulation. We report two variants that differ only at inference: \textbf{MADAR-GT} (both stages conditioned on GT references) and \textbf{MADAR-QAR} (Stage~2 conditioned on Stage~1 outputs, deployment scenario).
\subsubsection{Datasets, Setup, and Metrics.} Objaverse-XL~\cite{deitke2023objaverse} provides over 10M 3D objects from diverse web sources with varying quality; after filtering out geometrically degenerate, semantically ambiguous, and aesthetically poor objects, we sample 100K objects for training and reserve 2K mutually exclusive objects for testing, both following a random sampling protocol. All models use LoRA rank $r{=}16$, $\alpha{=}4.0$, with other training hyper-parameters (noise schedule, optimizer, learning rate, exponential moving average, resolution, etc.) following their original configurations. Phase~1 runs for 8K steps; Phase~2 freezes all Phase~1 parameters and trains only the CSFB modules for 2K steps. This amounts to training only 1\% of the total parameters, compared to full-parameter fine-tuning which typically requires 50K–200K steps on comparable datasets. 

At inference, our two-stage pipeline introduces $K$ overlapping frames ($K{=}2$ by default), making the increased frame count the primary factor for wall-clock time. For dense-view settings, we can optionally generate fewer total frames than the baseline while still achieving superior performance. For 2D evaluation on the test set, we report Fr\'echet Inception Distance (FID)$\downarrow$ (distribution-level), CLIP Score$\uparrow$, Peak Signal-to-Noise Ratio (PSNR)$\uparrow$, Learned Perceptual Image Patch Similarity (LPIPS)$\downarrow$, and Structural Similarity Index Measure (SSIM)$\uparrow$ (each computed per-view and averaged across views). We additionally adopt \textbf{MEt3R}$\downarrow$~\cite{asim2025met3r}, a pose-free measure of pair-wise cross-view consistency. For 3D reconstruction, we evaluate on the subset of 100 objects from Google Scanned Objects (GSO)~\cite{downs2022google} via NeuS~\cite{wang2021neus}. All meshes are normalized to a unit sphere and 100K points are uniformly sampled for comparison. We report Chamfer Distance$\downarrow$, F-Score$\uparrow$, Volume IoU$\uparrow$ (128$^3$ voxelization), Normal Consistency (NC)$\uparrow$ as the mean absolute cosine similarity between nearest-point normals, and Normal Angle Percentage (NAP)$\uparrow$ as the fraction of points with normal deviation below $30^\circ$.
\subsubsection{Base Models.} To demonstrate model-agnostic applicability, we select three representative models spanning both pixel-level reference paradigms and diverse backbone architectures: (i)~\textbf{V3D}~\cite{chen2024v3d}, a video diffusion model built on SVD~\cite{blattmann2023stable} with temporal attention and input channel concatenation; (ii)~\textbf{Zero123++}~\cite{shi2023zero123++}, based on SD2 v-prediction~\cite{rombach2022high}, which tiles views into a single grid and uses reference attention (K/V sharing) with FlexDiffuse~\cite{speed2022flexdiffuse} for global conditioning; (iii)~\textbf{SyncDreamer}~\cite{liu2024syncdreamer}, a non-video multi-view diffusion model with multi-view attention and input channel concatenation. Each is adapted with model-specific modifications (e.g., LoRA target layers, camera pose injection points, and reference pathway expansion details) provided in the Technical Supplement.
\begin{table*}[t]
\small
\centering
\begin{tabular}{llcccccc}
  \toprule
  Base Model & Method & CD$\downarrow$ & F@0.01$\uparrow$ (\%) & F@0.02$\uparrow$ (\%) & Vol.\ IoU$\uparrow$ (\%) & NC$\uparrow$ & NAP(\%)$\uparrow$ \\
  \midrule
  MV-AR~\cite{hu2025auto} & Original & 0.0723 & 2.94 & 5.37 & 23.84 & 0.4235 & 13.73 \\
  \midrule
  \multirow{3}{*}{\makecell{Zero123++\\~\cite{shi2023zero123++}}} & Original & 0.0734 & 3.92 & 4.58 & 19.86 & 0.4518 & 14.25 \\
   & MADAR-GT & 0.0558 & 5.68 & 7.23 & 24.85 & 0.5010 & 19.54 \\
   & MADAR-QAR & 0.0523 & 6.57 & 8.14 & 26.48 & 0.5234 & 21.37 \\
  \midrule
  \multirow{3}{*}{\makecell{SyncDreamer\\~\cite{liu2024syncdreamer}}} & Original & 0.0517 & 4.23 & 9.56 & 27.34 & 0.5432 & 23.18 \\
   & MADAR-GT & 0.0382 & 5.87 & 11.94 & 31.48 & 0.5893 & 28.76 \\
   & MADAR-QAR & 0.0348 & 6.94 & 13.87 & 33.62 & 0.6125 & 31.45 \\
  \midrule
  \multirow{3}{*}{\makecell{V3D\\~\cite{chen2024v3d}}} & Original & 0.0405 & 6.68 & 13.48 & 30.55 & 0.5767 & 27.39 \\
   & MADAR-GT & \underline{0.0306} & \underline{9.18} & \underline{17.15} & \underline{36.45} & \underline{0.6387} & \underline{34.28} \\
   & MADAR-QAR & \textbf{0.0268} & \textbf{11.24} & \textbf{20.37} & \textbf{39.82} & \textbf{0.6654} & \textbf{37.56} \\
  \bottomrule
\end{tabular}
\caption{3D reconstruction quality on GSO via NeuS. All meshes normalized to unit sphere; 100K points uniformly sampled. CD: symmetric L2$^2$. F@$\tau$: F-Score at threshold $\tau$ (in normalized space). NC: mean $|\cos|$ of nearest-point normals. NAP: fraction of points with normal deviation $<30^\circ$.}
\label{tab:3d_compare}
\end{table*}
\begin{table}[t]
\small
\centering
\begin{tabular}{lccc}
  \toprule
  Configuration & FID$\downarrow$ & LPIPS$\downarrow$ & CD$\downarrow$ \\
  \midrule
  V3D baseline              & 21.63 & 0.2614 & 0.0405 \\
  w. Two-stage QAR      & 16.92 & 0.2045 & 0.0337 \\
  w. Camera pose injection   & 14.61 & 0.1814 & \underline{0.0304} \\
  w. CSFB (MADAR-QAR)        & 12.97 & 0.1711 & \textbf{0.0268} \\
  \midrule
  w/o. CSFB (MADAR-GT)        & \underline{9.95} & \underline{0.1487} & 0.0329 \\
  w. CSFB (MADAR-GT)        & \textbf{9.56} & \textbf{0.1431} & 0.0306 \\
  \bottomrule
\end{tabular}
\caption{Component-level ablation. Rows 1--4 incrementally add components on MADAR-QAR. Row~5 removes CSFB from full MADAR-GT pipeline.}
\label{tab:ablation}
\end{table}
\begin{figure}[t]
\centering
\includegraphics[width=0.95\columnwidth]{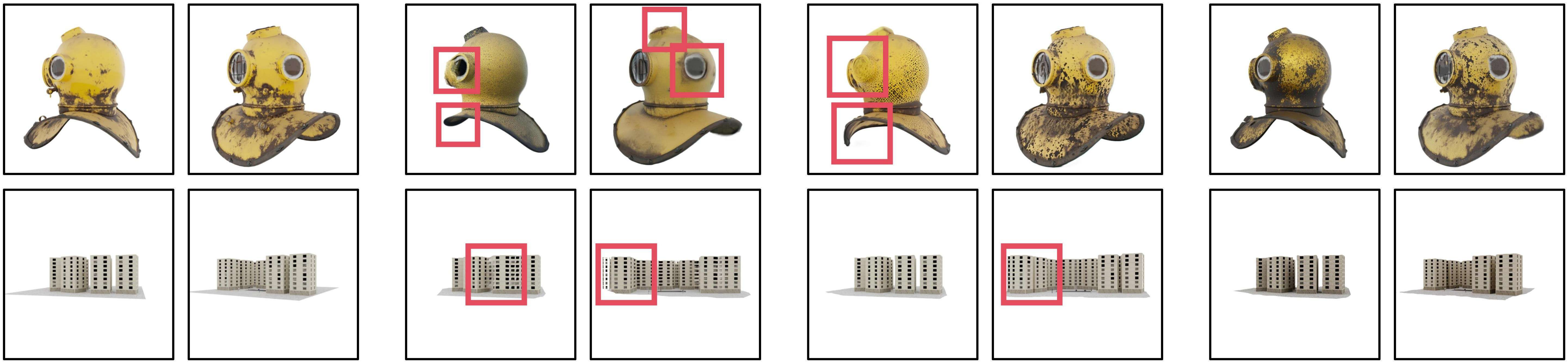}
\caption{Qualitative comparison of multi-view generation. From left to right: GT, MV-AR, MADAR-GT, and MADAR-QAR results. MV-AR shows geometric drift; MADAR-GT produces high per-frame quality but junction inconsistency.}
\label{fig5}
\end{figure}
\subsection{Results}
\subsubsection{Multi-View Generation.} Table~\ref{tab:2d_compare} reports 2D multi-view generation quality. MADAR consistently improves every base model on all metrics. The FID reduction is largest on V3D ($-55.8\%$ under MADAR-GT), as its temporal attention benefits most from halving $\Delta_{\max}$ from $\pi$ to $\pi/2$. CLIP Score improvements validate that explicit camera pose injection and LoRA components improve appearance fidelity, yielding higher semantic alignment. Improvements scale with base model capability: V3D (best baseline) gains the most, Zero123++ (weakest) shows smaller but still substantial gains. MADAR-QAR scores lower than MADAR-GT because both stages are trained on GT references, but at inference, Stage~2 sees only Stage~1 outputs, introducing error accumulation; thus MADAR-GT evaluates generation quality without error accumulation for 2D multi-view results.

MV-AR~\cite{hu2025auto} achieves the third-highest PSNR yet ranks last on most other metrics: its FID (31.28) trails Zero123++, and its MEt3R Overall (0.2614) is $6.6\times$ worse than V3D's (0.0394). This decoupling between per-frame accuracy and cross-view geometric fidelity exposes the autoregressive limitation: error accumulation progressively corrupts shared structure and consistency. Its Far MEt3R (0.4866) is $5.6\times$ worse than Near (0.0863), confirming that degradation accelerates with angular distance and that the loop‑closure problem arises between the first and last views.

Multi-view consistency decays monotonically with angular distance, as confirmed across all baselines. MADAR significantly narrows the Near-Far gap: V3D's Far MEt3R drops from 0.0596 to 0.0194 ($-67\%$); Zero123++'s Far MEt3R drops from 0.2678 to 0.1075 ($-60\%$). The larger gains at far angles directly validate the benefit of closer reference frames.

Table~\ref{tab:junction} quantifies stage-junction consistency. V3D Original shows near-identical junction and non-junction quality, confirming $\pm90^\circ$ is not inherently problematic. Prior anchor-based methods generate anchors then infill intermediate frames, causing periodic consistency issues at boundaries. Under MADAR-GT, this pattern emerges: junction LPIPS (0.2041) degrades $55\%$ relative to non-junction (0.1317), since Stage~2 has no mechanism to align with Stage~1 outputs at overlapping views. MADAR-QAR eliminates this jump: junction LPIPS and MEt3R closely track non-junction.
\subsubsection{3D Reconstruction.} Table~\ref{tab:3d_compare} evaluates downstream 3D reconstruction via NeuS on GSO. The ranking by 3D quality differs substantially from the 2D ranking, revealing what matters most for 3D geometry. MV-AR produces among the worst 3D despite competitive PSNR, while SyncDreamer outperforms it on all 3D metrics despite lower PSNR, confirming that cross-view consistency, rather than per-frame accuracy, determines 3D reconstruction quality. Unlike autoregressive methods whose first and last views lack explicit alignment, MADAR's Stage~2 conditions on both arc endpoints, inherently enforcing loop-closure consistency. MADAR improves 3D quality for every base model. MADAR-QAR on V3D achieves CD 0.0268 ($-34\%$) and IoU 39.82\% (+30\%), indicating better overall shape reconstruction; NC reaches 0.6654 (+15\%) and NAP 37.56\% (+37\%), reflecting smoother and more consistent local surface normals. Notably, MADAR-QAR outperforms MADAR-GT on 3D metrics for all base models, reversing the 2D trend. MADAR-GT's higher per-frame accuracy comes with un-reconstructed overlapping frames that create local discontinuities; these lead to conflicting multi-view gradients that force NeuS to converge to a blurred compromise. MADAR-QAR tolerates some error accumulation but ensures seamless geometric continuity across the junction, which matters more for 3D surface optimization.
\subsubsection{Qualitative Analysis.} Figure~\ref{fig5} shows multi-view results. MV-AR exhibits progressive geometric drift---structures distort at distant views due to error accumulation. MADAR-GT produces sharp individual frames but reveals inconsistency at the stage junction. MADAR-QAR maintains geometric consistency across all views.
\subsubsection{Ablation Study.} Table~\ref{tab:ablation} reports component-level ablation on V3D. The two-stage QAR decomposition alone yields the largest contribution: FID drops from 21.63 to 16.92 ($-22\%$), LPIPS from 0.2614 to 0.2045 ($-22\%$), CD from 0.0405 to 0.0337 ($-17\%$). This validates that reducing $\Delta_{\max}$ from $\pi$ to $\pi/2$ is the primary driver of improved consistency.

Camera pose injection provides the second-largest gain: FID 14.61, LPIPS 0.1814, CD 0.0304. AdaIN supplies per-pixel spatial awareness, while relative pose encodes reference-target geometric offsets, together reducing reliance on implicit geometry inference.

CSFB closes the remaining gap in 2D generation quality to the idealized error-free upper bound (Row~4 vs. Row~5), and also pushes that bound further (Row~5 vs. Row~6). These feature-level structural priors complement pixel-level reference conditioning and improve 3D reconstruction quality.
\section{Conclusion}
We presented MADAR, a lightweight fine-tuning scheme that adapts multi-view diffusion models into a two-stage quasi-autoregressive paradigm, halving the maximum angular extrapolation distance. Experiments on V3D, Zero123++, and SyncDreamer confirm consistent improvements in both 2D multi-view quality and downstream 3D reconstruction. Future work may explore more effective mitigation of cross-stage error accumulation and extension to general scenes beyond object-centric reconstruction.
\bibliography{aaai2027}
\end{document}